\documentclass[11pt,letterpaper,logo]{main}
\usepackage[numbers,sort&compress,square]{natbib}

\title{Merge Once, Then Distill: Rethinking When to Use Expert Weights in Multi-Teacher On-Policy Distillation}
\runningtitle{Merge Once, Then Distill: Rethinking When to Use Expert Weights in MOPD}

\author{%
  \textbf{Yongxian Wei}\textsuperscript{1}\quad
  \textbf{Jiafei Lyu}\textsuperscript{2}\quad
  \textbf{Saiyong Yang}\textsuperscript{2}\quad
  \textbf{Chun Yuan}\textsuperscript{1}\quad
  \textbf{Li Shen}\textsuperscript{3}%
}
\affiliations{%
  \textsuperscript{1}Tsinghua University\qquad
  \textsuperscript{2}Tencent Hunyuan\qquad
  \textsuperscript{3}Sun Yat-sen University%
}
\correspondingauthor{%
  \textbf{Email}\enspace
  \href{mailto:weiyx23@mails.tsinghua.edu.cn}{\texttt{weiyx23@mails.tsinghua.edu.cn}},\enspace
  \href{mailto:yuanc@sz.tsinghua.edu.cn}{\texttt{yuanc@sz.tsinghua.edu.cn}},\enspace
  \href{mailto:mathshenli@gmail.com}{\texttt{mathshenli@gmail.com}}%
}

\begin{abstract}
Multi-teacher on-policy distillation (MOPD) consolidates the capabilities of multiple domain experts to build a single model that can perform tasks across these domains. However, existing MOPD methods face the twin challenges of slow convergence from a supervised fine-tuning (SFT) model and incomplete recovery of expert performance. In this paper, we rethink when to use expert weights in MOPD and find that a strong initial merge lets ordinary MOPD outperform fully trained baselines early in training. Yet this strong initialization exposes a new challenge when the merged model matches or exceeds its teacher, because direct imitation can assign negative advantages even in valid responses and erode those strengths. Based on this rethinking, we propose Merge-Guided MOPD, which initializes the student from the merge and reuses that merge as an online reference so that the student learns where it lags while retaining existing strengths. Specifically, it combines a domain-specific proxy teacher that incorporates merged token preferences, stopping correction that preserves expert stopping behavior, and selective down-weighting that reduces penalties on verified student responses. Experiments on SmolLM3-3B and Qwen3-4B show that from a strong merge, just 25 steps of ordinary MOPD already outperform the fully trained state-of-the-art methods Open-MOPD and IM-MOPD, achieving \(8\times\) and \(4\times\) step speedups. Merge-Guided MOPD achieves final mean recovery of 102.49\% and 99.96\%, outperforming Open-MOPD and IM-MOPD by 14.31 and 11.02 percentage points,~respectively.
\par\smallskip
\noindent\textcolor{gblue9}{\textbf{Code}}\enspace
\url{https://github.com/WalkerWorldPeace/merge-guided-mopd}
\end{abstract}

\begin{document}
\raggedbottom
\clubpenalty=10000
\widowpenalty=10000
\brokenpenalty=10000
\setlength{\emergencystretch}{1.2em}

\maketitle

\begin{figure}[H]
\centering
\includegraphics[width=0.98\textwidth]{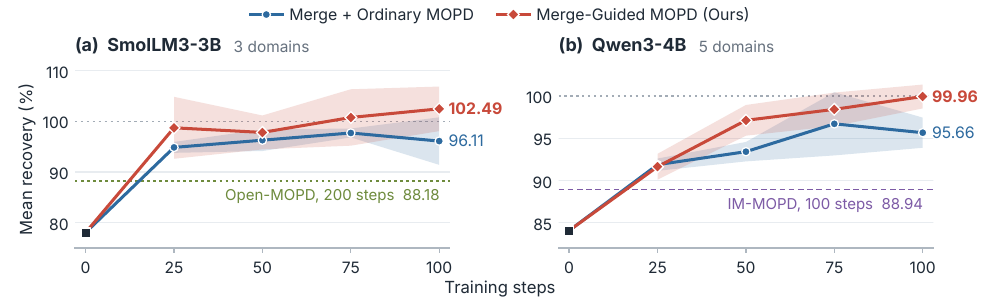}
\caption{When a merged model (square) initializes the MOPD student, Merge + Ordinary MOPD outperforms the fully trained state-of-the-art methods Open-MOPD (200 steps) and IM-MOPD (100 steps) in just 25 steps, achieving \(8\times\) and \(4\times\) step speedups. Merge-Guided MOPD further improves recovery across training and finishes higher on both models. Recovery is normalized from the SFT model (0\%) to each domain expert (100\%).}\label{fig:1}
\end{figure}
\suppressfloats[t]

\section{Introduction}\label{sec:1}

Modern post-training often requires a single model to master multiple specialized domains without multiplying deployment cost. Multi-teacher on-policy distillation (MOPD) meets this need by training domain experts independently and consolidating them into one student through supervision on prefixes that the student generates. In the comparison of Ma et al.~\citep{mopd}, this two-stage pipeline avoids cross-domain gradient interference and retains more single-domain gains than mixed-domain reinforcement learning (Mix RL). Compared with Mix RL, MOPD allows each domain to use its own RL recipe~\citep{longcat-flash-thinking} before consolidating their capabilities into a single model.

However, existing MOPD methods face two challenges in consolidating domain experts. First, distillation from a supervised fine-tuning (SFT) model or simple weight averaging converges slowly, particularly on long-horizon reasoning and multi-turn tool use. Second, existing pipelines still fall short of fully recovering single-domain expert performance across tasks. Recent methods attempt to accelerate training by reweighting domain budgets (Open-MOPD~\citep{open-mopd}) or merging expert task vectors~\citep{task-arithmetic} during distillation, either periodically (IM-MOPD~\citep{im-mopd}) or at every step (P\textsuperscript{2}-MOPD~\citep{p2-mopd}). However, it remains unclear whether merging expert weights during distillation provides additional benefits when the student starts from a strong merge.

In this paper, we rethink when to use expert weights in MOPD by contrasting merging before distillation with merging during distillation. To track progress across tasks, we normalize each domain score from the SFT model (0\%) to its domain expert (100\%) and average across domains as \emph{mean recovery}. We find that merging during distillation helps substantially when the student starts from the SFT model. By contrast, a strong merge before distillation lets just 25 steps of ordinary MOPD outperform fully trained baselines, and continuing to merge weights during distillation brings little additional gain (Figures~\ref{fig:1} and~\ref{fig:2}). Yet this strong initialization exposes a new challenge when the merged model already matches or exceeds its teacher (Figure~\ref{fig:3}). Although the merged student still trails its expert on some tasks, it already matches or outperforms individual experts in other domains. Under direct expert supervision, a sampled token receives a negative advantage whenever the expert assigns it lower probability than the student does, even in a valid response. Consequently, continued imitation can erode capabilities that the merged student already holds.

Based on this rethinking, we propose Merge-Guided MOPD to address this new challenge so that the student learns where it lags while retaining strengths where it already matches or exceeds its teacher. We merge the domain experts once before distillation, initialize the student with the merged weights, and reuse the merged model alongside the shared base and domain experts as an online reference. Differences between the merged and base predictions capture how merging shifted token preferences across experts. This reference therefore lets us retain merged token preferences alongside expert guidance.

Specifically, Merge-Guided MOPD uses this online reference to guide distillation through three components. We first construct a \emph{domain-specific proxy teacher} that retains merged token preferences while anchoring supervision on each domain expert, following prior methods that shift logits~\citep{proxy-tuning,w2s-opd,direct-opd}. At each prefix, it adds a domain-weighted logit difference between the merged and base models to the domain expert's logits. Because this vocabulary-wide shift can also transfer stopping behavior across domains with different response lengths, we introduce \emph{stopping correction}. The proxy teacher preserves the probabilities that the domain expert assigns to ending reasoning, ending the response, and continuing generation. At every valid prefix, we use a forward KL loss to align the student's distribution over these three outcomes with the expert's. Even with stopping correction, token-level supervision can still penalize valid alternative reasoning paths or implementations, so we apply \emph{selective down-weighting} using online response verification. When a completed response passes verification, we halve negative advantages on its sampled content tokens while leaving positive advantages unchanged.

\begin{samepage}
Experiments on the three-domain SmolLM3-3B suite and the five-domain Qwen3-4B suite show that our approach resolves both initial challenges (Figure~\ref{fig:1}). From the merged model, ordinary MOPD needs only 25 steps to outperform the fully trained state-of-the-art baselines Open-MOPD (200 steps) and IM-MOPD (100 steps), achieving \(8\times\) and \(4\times\) step speedups, respectively. Merge-Guided MOPD reaches 102.49\% mean recovery on SmolLM3-3B and 99.96\% on Qwen3-4B, surpassing the corresponding baselines by 14.31 and 11.02 percentage points.

\end{samepage}
Our main contributions are as follows:
\begin{itemize}
\item We rethink when expert weights should enter MOPD and show that a strong merge before distillation accelerates convergence and leaves little gain from merging weights during distillation. At the same time, we identify capability erosion where the merged student already matches or exceeds its domain expert.
\item Based on this finding, we propose Merge-Guided MOPD, which reuses the merged model as an online reference through a domain-specific proxy teacher, stopping correction, and selective down-weighting on verified responses.
\item Across RL-trained and mixed SFT/RL expert pools on SmolLM3-3B and Qwen3-4B, ordinary MOPD from the merge outperforms fully trained Open-MOPD and IM-MOPD in just 25 steps, achieving \(8\times\) and \(4\times\) step speedups. From the same merge, Merge-Guided MOPD improves both final and step-averaged recovery over ordinary MOPD, reaching 102.49\% and 99.96\%.
\end{itemize}

\section{Related Work}\label{sec:2}

\subsection{Model Merging}\label{sec:2-1}

Model merging consolidates the capabilities of multiple specialists into a single model by combining their parameters directly in weight space. Early methods such as Model Soups~\citep{model-soups} average fine-tuned weights directly, whereas Task Arithmetic~\citep{task-arithmetic} adds a weighted sum of expert task vectors to the shared base. To reduce cross-task interference, TIES-Merging~\citep{ties-merging} trims small updates and resolves sign conflicts, while DARE~\citep{dare} randomly drops and rescales parameter updates. More recently, SWUDI~\citep{swudi} merges task vectors without training data by applying a closed-form solution in their principal subspace while retaining the average update in the remaining directions. However, even a strong merged model falls short of individual experts in some domains while matching or outperforming them in others.

\subsection{On-Policy Distillation}\label{sec:2-2}

On-policy distillation (OPD) trains a student on prefixes from its own generated responses rather than fixed teacher trajectories. In GKD~\citep{gkd}, the student samples responses online and learns from the teacher's predictions on the resulting prefixes. Open-MOPD~\citep{open-mopd} extends this setup to multiple domain experts by balancing token shares across domains, adjusting domain budgets based on recent rewards, and refreshing rewards when it reuses rollouts. Within single-teacher OPD, W2S-OPD~\citep{w2s-opd} and Direct-OPD~\citep{direct-opd} use probability shifts from weaker models to supervise stronger students, while OPDVR~\citep{opdvr} and SG-OPD~\citep{sg-opd} gate token updates through answer verification. In MOPD, response lengths vary sharply across domains.

\newpage
\subsection{Combining Model Merging with MOPD}\label{sec:2-3}

Recent studies combine parameter merging with MOPD to accelerate multi-domain consolidation, yet they differ on whether expert weights should act before or during distillation. Wu et al.~\citep{consolidating-rlvr} observe that merging existing experts takes minutes and matches Mix RL or MOPD in several settings. One line of subsequent work initializes the student by weight averaging and continues injecting expert weights during distillation. For instance, IM-MOPD~\citep{im-mopd} periodically re-merges task vectors when domain recovery falls below a threshold, whereas P\textsuperscript{2}-MOPD~\citep{p2-mopd} learns layer-wise merging weights at every step. A second line adapts training allocation or auxiliary teachers around merged checkpoints. Specifically, CA-MOPD~\citep{ca-mopd} rescales domain distillation weights from score gaps, while RGBM~\citep{rgbm} trains and merges high-residual branches under a Fisher approximation. Concurrent work by Liang et al.~\citep{branch-and-consolidate} averages the student with domain experts to form an auxiliary teacher on separate prompts. By contrast, we find that starting from a strong merge before distillation sharply reduces the gain from merging expert weights during distillation. Merge-Guided MOPD therefore merges the experts once to initialize the student and reuses that merge to guide supervision on the student's own rollouts.

\section{Rethinking When to Merge Expert Weights}\label{sec:3}

We investigate whether expert weights are most useful for initializing the student before distillation, updating it during distillation, or both. We first show that merging expert weights during distillation (online merging) substantially accelerates the recovery of expert performance when the student starts from an SFT model (Section~\ref{sec:3-1}). However, when the student starts from a strong merged model, ordinary MOPD already recovers expert performance rapidly, leaving little room for further gains from online merging (Section~\ref{sec:3-2}). Finally, we show that a strong merged model can outperform individual experts in some domains, where continued imitation can erode its initial advantage (Section~\ref{sec:3-3}).

\textbf{Models and recovery metrics.} We evaluate two public suites of domain experts based on SmolLM3-3B~\citep{open-mopd} and Qwen3-4B~\citep{im-mopd}, following the experimental protocols described in Section~\ref{sec:5-1}. The former covers mathematics, code, and instruction following (IF), while the latter covers medicine, law, finance, instruction following, and tool use. For each domain, we measure the fraction of the performance gap between the SFT model and the corresponding expert that the student closes. We assign 0\% recovery to the SFT model and 100\% to the expert, then give each domain equal weight when computing mean recovery. We report final mean recovery at step 100 and define step-averaged recovery as the average across steps 25, 50, 75, and 100.

\begin{samepage}
\textbf{Ordinary MOPD objective.} Given a prompt \(x_i\) from domain \(d\), the student \(p_\theta\) samples a response \(y_i\) of length \(T_i\). At each prefix \(h_{it}=(x_i,y_{i,<t})\), ordinary MOPD sets the teacher distribution \(q\) to the frozen domain expert \(p_{E_d}\) and computes the sampled-token advantage \(A_{it}=\log q(y_{it}\mid h_{it})-\log p_\theta(y_{it}\mid h_{it})\)~\citep{minillm,on-policy-distillation}. During differentiation, we hold \(A_{it}\) constant and minimize the loss~\citep{grpo} averaged over batch \(\mathcal B\) and response length \(T_i\),
\[
\mathcal L_{\rm sample}(\theta)=-\frac{1}{|\mathcal B|}\sum_{i\in\mathcal B}
\frac{1}{T_i}\sum_{t=1}^{T_i}A_{it}\log p_\theta(y_{it}\mid h_{it}).
\]
Tokens with \(A_{it}>0\) increase in log-probability under \(\theta\), whereas tokens with \(A_{it}<0\) are pushed down.

\end{samepage}
\newpage
\begin{figure}[t]
\centering
\includegraphics[width=\linewidth]{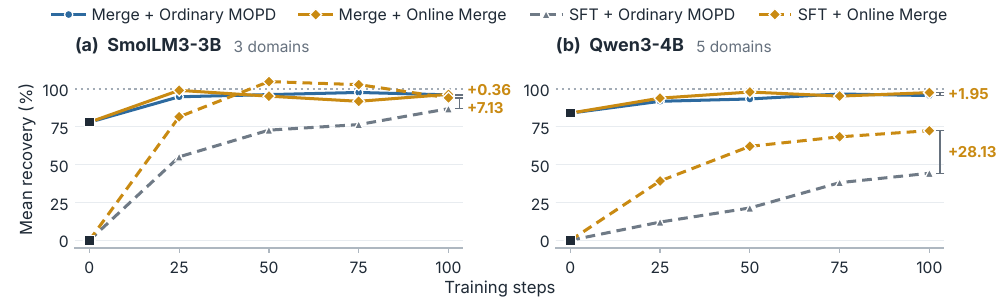}
\caption{Online merging yields large gains when the student starts from an SFT model (dashed), whereas those gains shrink sharply from a strong merged model (solid). On SmolLM3-3B (left) and Qwen3-4B (right), brackets mark step-100 differences relative to ordinary MOPD from the same initialization.}\label{fig:2}
\end{figure}

\subsection{Online Merging Accelerates Recovery from an SFT Model}\label{sec:3-1}

After 50 steps of ordinary MOPD from the SFT model, Qwen3-4B closes 80.90\% of the performance gap on FinQA but only 7.48\% on MedQA. This disparity raises the question of whether direct updates along expert task vectors can accelerate learning in domains where recovery remains slow. For each domain \(d\in\{1,\dots,D\}\), we define the expert task vector as \(\tau_d=\theta_{E_d}-\theta_B\), where \(\theta_B\) denotes the parameters of the shared SFT model. We assign each expert a scalar merging weight \(\alpha_{d,k}\) that is shared across all layers~\citep{adamerging,apgd} and initialize these weights to zero. At each training step \(k\), we scale each task vector by the change in its merging weight and add the sum to the standard optimizer update \(u_k\).
\[
\theta_{k+1}
= \theta_k + u_k
+ \sum_{d=1}^{D}(\alpha_{d,k+1}-\alpha_{d,k})\,\tau_d .
\]
At each step, Adam synchronously updates all merging weights \(\alpha_{d,k}\) using the directional derivatives \(\langle g_k,\tau_d\rangle\), where \(g_k=\nabla_\theta\mathcal L_k(\theta_k)\) is the current MOPD gradient. When \(\langle g_k,\tau_d\rangle<0\), expert \(d\)'s task vector is a descent direction for the MOPD loss, so the student can take an extra step along \(\tau_d\) beyond \(u_k\) to accelerate convergence.

The student achieves higher mean recovery after 50 steps with online merging than after 100 steps of ordinary MOPD (Figure~\ref{fig:2}). On SmolLM3-3B, mean recovery reaches 104.88\% at step 50, surpassing both 100-step ordinary MOPD (86.97\%) and the expert reference of 100\%. On Qwen3-4B, it reaches 62.11\% at step 50 and 72.47\% at step 100, compared with 44.34\% for 100-step ordinary MOPD.

\subsection{Online Merging Adds Little After a Strong Initial Merge}\label{sec:3-2}

We next test how much benefit online merging retains when the student starts from a strong initial merge obtained with SWUDI~\citep{swudi} (Figure~\ref{fig:2}). Unlike the dashed SFT curves, the two merge-initialized curves stay close throughout training and finish with small step-100 differences. Specifically, the step-averaged gain of online merging drops from 23.00 to $-0.58$ points on SmolLM3-3B (95.67\% vs.\ 96.25\%) and from 31.57 to 1.79 points on Qwen3-4B (96.21\% vs.\ 94.42\%). Thus, once a strong merge injects expert weights before training, online merging adds little further recovery.

\begin{table}[t]
\centering
\begin{minipage}[b]{0.51\textwidth}
\captionsetup{type=table,font=footnotesize,justification=raggedright,skip=5.4pt}
\caption{From a strong merge on Qwen3-4B, online merging trades off gains in some domains against drops in others, yielding little net recovery gain over ordinary MOPD. Bold marks the higher 100-step score on raw benchmarks and mean recovery (\%) in the shaded row.}
\label{tab:1}
\fontsize{9.0}{11.0}\selectfont
\newcommand{\resultCell}[1]{#1}
\newcommand{\resultPair}[2]{%
  \mbox{#1\hspace{0.9pt}{\color{black!75}\fontsize{8}{9.5}\selectfont$\pm$\hspace{0.9pt}#2}}%
}

\setlength{\tabcolsep}{2.0pt}
\begin{tabularx}{\linewidth}{@{}>{\raggedright\arraybackslash}Xcccc@{}}
\toprule
 & \multicolumn{2}{c}{\textbf{Reference models}} & \multicolumn{2}{c}{\textbf{MOPD at step 100}} \\
\cmidrule(lr){2-3}\cmidrule(lr){4-5}
\textbf{Benchmark} & Expert & Merged model & Ordinary & + online merge \\
\midrule
MedQA & 79.79 & 77.06 & 77.42 & \textbf{78.84} \\
CaseHOLD & 73.13 & 73.08 & \textbf{72.84} & 71.56 \\
FinQA & 75.33 & 75.07 & \textbf{74.40} & 74.11 \\
IFBench & 56.78 & 58.11 & 58.26 & \textbf{58.67} \\
\ensuremath{\tau^{2}} & 78.95 & 39.47 & 80.99 & \textbf{86.84} \\
\addlinespace[1.6pt]
\rowcolor{resultshade}
\textbf{Recovery} & 100.00 & 84.06 & 95.66 & \textbf{97.61} \\
\bottomrule
\end{tabularx}
\par\vspace{0pt}
\end{minipage}\hfill
\begin{minipage}[b]{0.46\textwidth}
\captionsetup{type=table,font=footnotesize,justification=raggedright}
\caption{After a strong initial merge, online merging no longer adds positive expert task vectors during distillation. Entries report cumulative online merging weights at step 100 on Qwen3-4B ($\alpha_{d,0}=0$), which grow strongly positive from the SFT model but turn negative across all domains from the merged model.}
\label{tab:2}
\fontsize{9.0}{11.0}\selectfont
\newcommand{\resultCell}[1]{#1}
\newcommand{\resultPair}[2]{%
  \mbox{#1\hspace{0.9pt}{\color{black!75}\fontsize{8}{9.5}\selectfont$\pm$\hspace{0.9pt}#2}}%
}

\setlength{\tabcolsep}{3pt}
\begin{tabularx}{\linewidth}{@{}>{\raggedright\arraybackslash}X*{2}{w{c}{61pt}}@{}}
\toprule
 & \multicolumn{2}{c}{\textbf{Student initialization}} \\
\cmidrule(lr){2-3}
\textbf{Expert domain} & SFT model & Merged model \\
\midrule
Medicine & \(\mathord{+}0.40\) & \(\mathord{-}0.03\) \\
Law & \(\mathord{+}0.24\) & \(\mathord{-}0.23\) \\
Finance & \(\mathord{+}0.42\) & \(\mathord{-}0.19\) \\
Instruction following & \(\mathord{+}0.46\) & \(\mathord{-}0.11\) \\
Tool use & \(\mathord{+}0.58\) & \(\mathord{-}0.07\) \\
\bottomrule
\end{tabularx}
\par\vspace{0pt}
\end{minipage}
\end{table}

To understand why online merging yields limited gains after a strong initial merge, we examine domain scores and cumulative merging weights (Tables~\ref{tab:1} and~\ref{tab:2}). On Qwen3-4B, the merged model already approaches or exceeds expert performance in four domains, and ordinary MOPD closes the remaining gap on \(\tau^2\)-Bench. Online merging improves performance on MedQA, IFBench, and \(\tau^2\)-Bench but reduces performance on CaseHOLD and FinQA relative to ordinary MOPD. At step 100, the cumulative merging weights are positive in all five domains for the SFT initialization and negative for the merged initialization. These results suggest that further merging can improve performance in individual domains while yielding little improvement in mean recovery across domains.

\subsection{Merge Choice Shapes What the Student Must Learn and Retain}\label{sec:3-3}

\begin{figure}[t]
\centering
\includegraphics[width=\linewidth]{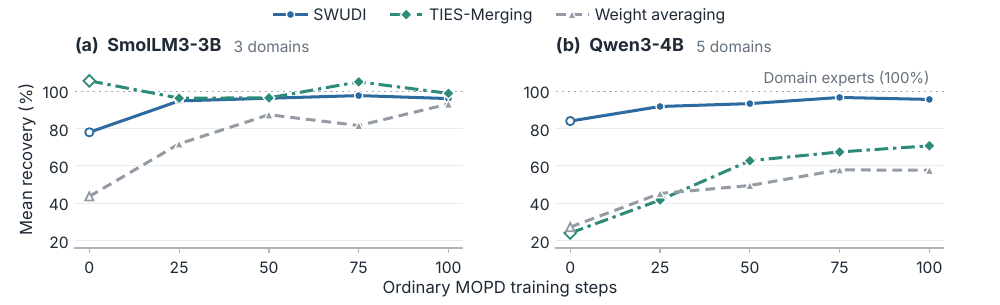}
\caption{Ordinary MOPD can close a gap to the experts or erode a merge's initial advantage. On SmolLM3-3B (left), mean recovery rises from 78.04\% to 96.11\% with SWUDI, while TIES-Merging starts above the expert reference (100\%) and ends below it (105.64\% to 98.92\%). On Qwen3-4B (right), where the domain experts combine heterogeneous SFT and RL models, SWUDI leads at every checkpoint (84.06\% to 95.66\%).}\label{fig:3}
\end{figure}

We finally compare how weight averaging, TIES-Merging, and SWUDI shape ordinary MOPD trajectories across both suites (Figure~\ref{fig:3}). On SmolLM3-3B, weight averaging and SWUDI both improve substantially during distillation, whereas TIES-Merging starts above the expert reference and loses that initial lead. On Qwen3-4B, where the largest expert task vector has nearly 14 times the \(L_2\) norm of the smallest, weight averaging and TIES-Merging start below 28\% recovery and remain far behind SWUDI. SWUDI normalizes each expert's layer-wise objective term by its squared Frobenius norm~\citep{swudi}, which prevents experts with large task vectors from dominating the merged solution.

Yet a strong merge also creates asymmetric supervision demands across domains, leaving the student behind one expert while ahead of another. On Qwen3-4B, SWUDI starts far below the \(\tau^2\) expert (39.47 vs.\ 78.95) yet already exceeds the IFBench expert (58.11 vs.\ 56.78), while ordinary MOPD slightly lowers its near-expert initial scores on CaseHOLD and FinQA (Table~\ref{tab:1}). Capability erosion is even clearer on SmolLM3-3B when distillation starts from TIES, which initially outscores both the code and IF experts yet drops below the 100\% expert reference after 100 steps of ordinary MOPD.

\section{Merge-Guided MOPD}\label{sec:4}

\begin{figure}[t]
\centering
\includegraphics[width=\linewidth]{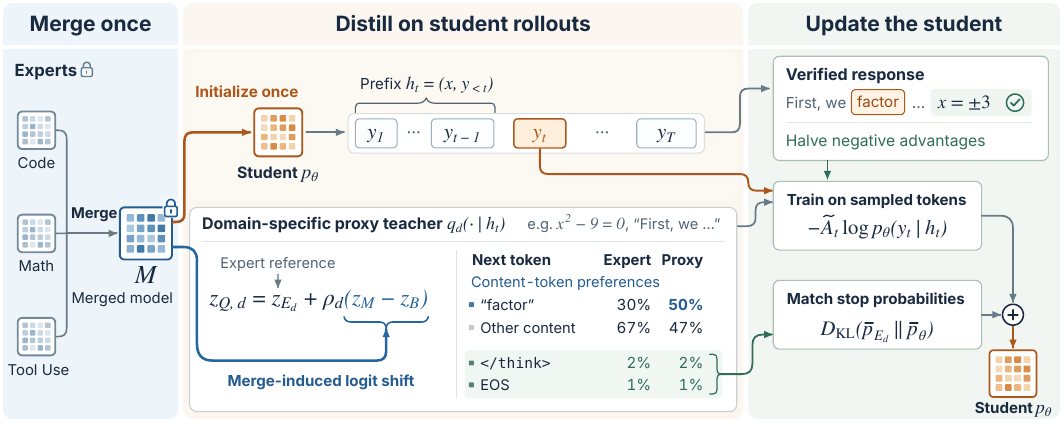}
\caption{Overview of Merge-Guided MOPD. \textbf{Left.} Domain experts are merged once before distillation to form \(M\). \textbf{Center.} The merged model \(M\) initializes the student and supplies the logit shift \(z_M-z_B\). We add this shift to the domain expert's logits with weight \(\rho_d\) to form proxy logits, then construct a proxy teacher distribution that preserves the expert's stop probabilities. \textbf{Right.} We halve negative advantages in responses that pass verification and update the student with the sampled-token loss and the stopping loss.}\label{fig:4}
\end{figure}

A strong merge often trails individual experts in some domains yet already matches or exceeds them in others, where direct expert supervision can erode initial strengths. To help the student improve in weaker domains while preserving existing strengths, we propose Merge-Guided MOPD (Figure~\ref{fig:4}). We merge the domain experts once before distillation to form \(M\), initialize the student \(p_\theta\) from \(M\), and update only \(\theta\) during distillation. Merge-Guided MOPD uses a domain-specific proxy teacher (Section~\ref{sec:4-1}) to guide online distillation, with stopping correction (Section~\ref{sec:4-2}) and selective down-weighting (Section~\ref{sec:4-3}) addressing two remaining limitations.

\FloatBarrier

\subsection{Domain-Specific Proxy Teacher}\label{sec:4-1}

We first construct a domain-specific proxy teacher that incorporates the merged model's token preferences into the supervision provided by each domain expert. The domain expert \(E_d\) alone provides no signal about how merging reshaped token preferences, whereas the merged model \(M\) alone weakens supervision where it still trails \(E_d\). Following prior work on logit shifting~\citep{proxy-tuning,w2s-opd,direct-opd}, we add the logit difference between \(M\) and the shared base \(B\) to the expert's logits with a domain-specific weight \(\rho_d\).

Specifically, at prefix \(h_t=(x,y_{<t})\), let \(z_X(v\mid h_t)\) denote the logit of token \(v\in\mathcal V\) under model \(X\in\{E_d,M,B\}\). Given \(\rho_d\in[0,1]\), we define the proxy logits as
\[
z_{Q,d}(v\mid h_t)
= z_{E_d}(v\mid h_t)
+ \rho_d\bigl[z_M(v\mid h_t)-z_B(v\mid h_t)\bigr].
\]
If \(M\) increases the log-probability ratio of token \(v\) to token \(u\) relative to \(B\), we add a fraction \(\rho_d\) of this increase to the expert's logit gap. When \(\rho_d=0\), the proxy logits \(z_{Q,d}\) reduce to \(z_{E_d}\).

\subsection{Stopping Correction}\label{sec:4-2}

We next separate stopping decisions from content-token selection to reduce the effect of cross-domain logit shifts on the length of generated responses. Because reasoning lengths vary substantially across domains, the vocabulary-wide logit shift \(z_M-z_B\) can transfer inappropriate stopping behavior from the merged model to the proxy teacher. Moreover, the sampled-token loss \(\mathcal L_{\rm sample}\) provides no direct supervision on stopping probabilities at prefixes where the student generates a content token~\citep{solving-without-stopping}. We therefore preserve the domain expert's stop probabilities when constructing the proxy teacher distribution and separately supervise the student's stopping behavior at every valid prefix. A forward KL loss aligns the probabilities that the student and expert assign to ending reasoning, ending the response, and continuing generation.

Specifically, let \(\mathcal T_{\rm stop}=\{k_{\rm think},k_{\rm eos}\}\) denote the end-of-thinking and end-of-response tokens, with content vocabulary \(\mathcal V_{\rm cont}=\mathcal V\setminus\mathcal T_{\rm stop}\). For any distribution \(p\), let \(P^{\rm stop}(h_t)=\sum_{k\in\mathcal T_{\rm stop}}p(k\mid h_t)\), and write \(Z_{Q,d}(h_t)=\sum_{u\in\mathcal V_{\rm cont}}e^{z_{Q,d}(u\mid h_t)}\). From \(z_{Q,d}\), we construct the proxy teacher distribution
\[
q_d(v\mid h_t)=
\begin{cases}
p_{E_d}(v\mid h_t), & v\in\mathcal T_{\rm stop},\\[4pt]
\dfrac{1 - P_{E_d}^{\rm stop}(h_t)}{Z_{Q,d}(h_t)}\,e^{z_{Q,d}(v\mid h_t)}, & v\in\mathcal V_{\rm cont}.
\end{cases}
\]
By construction, \(q_d\) sums to \(1\) over \(\mathcal V\) and preserves pairwise log-probability ratios \(z_{Q,d}(v\mid h_t)-z_{Q,d}(u\mid h_t)\) among content tokens. At each valid prefix \(h_{it}\), let \(\bar p(h_{it})=\bigl(p(k_{\rm think}\mid h_{it}),\,p(k_{\rm eos}\mid h_{it}),\,1-P^{\rm stop}(h_{it})\bigr)\) denote the three-way stopping distribution. We align the student with the domain expert across batch \(\mathcal B\) via
\[
\mathcal L_{\rm stop}(\theta)
= \frac{1}{|\mathcal B|}\sum_{i\in\mathcal B}
  \frac{1}{T_i}\sum_{t=1}^{T_i}
  D_{\mathrm{KL}}\!\bigl(\bar p_{E_{d_i}}(h_{it})\,\big\|\,\bar p_\theta(h_{it})\bigr).
\]
This loss reuses logits from the same student forward pass and includes truncated rollouts whose sampled-token advantages are set to zero. Because this forward KL term matches stop probabilities directly, it still pushes stop logits up when the student rarely samples a stop token, while pushing them down when the student stops too early (Appendix~\ref{app:3}).

\subsection{Selective Down-Weighting of Negative Advantages}\label{sec:4-3}

Even with stopping correction, the proxy teacher \(q_d\) can assign lower probabilities than the student to tokens in a valid alternative solution. Because a problem often admits multiple valid reasoning paths or implementations, sampled content tokens in a correct response can still satisfy \(q_{d_i}(y_{it}\mid h_{it})<p_\theta(y_{it}\mid h_{it})\) and receive negative advantages \(A_{it}<0\)~\citep{opdvr,sg-opd}. To reduce these penalties while retaining token-level supervision, we halve negative advantages on sampled content tokens whenever a response~passes~verification.

Specifically, let \(J_{d_i}(x_i,y_i)\in\{0,1\}\) indicate whether a normally terminated response \(y_i\) passes online verification, and set \(A_{it}=\log q_{d_i}(y_{it}\mid h_{it})-\log p_\theta(y_{it}\mid h_{it})\). We define the weighted sampled-token advantage \(\widetilde A_{it}=w_{it}A_{it}\) with
\[
w_{it}=
\begin{cases}
\tfrac{1}{2}, & J_{d_i}(x_i,y_i)=1,\ y_{it}\in\mathcal V_{\rm cont},\ \text{and}\ A_{it}<0,\\[2pt]
1, & \text{otherwise}.
\end{cases}
\]
Because verification provides a single judgment per response, we reduce the magnitude of negative advantages while preserving their signs and retaining token-level teacher feedback. We combine the weighted sampled-token loss with the prefix-level stopping loss to form the Merge-Guided~MOPD~objective
\[
\mathcal L_{\rm MG}(\theta)
= -\frac{1}{|\mathcal B|}\sum_{i\in\mathcal B}\!\frac{1}{T_i}\!\sum_{t=1}^{T_i}\widetilde A_{it}\log p_\theta(y_{it}\mid h_{it})
  \!+\! \mathcal L_{\rm stop}(\theta).
\]
Each batch requires a single student update, while the frozen merged model continues to guide distillation without further parameter merging.

\section{Experiments}\label{sec:5}

\subsection{Experimental Setup}\label{sec:5-1}

We evaluate Merge-Guided MOPD on the two multi-domain suites from Open-MOPD~\citep{open-mopd} and IM-MOPD~\citep{im-mopd}, covering three RL experts on SmolLM3-3B and five SFT and RL experts on Qwen3-4B.

\textbf{Expert pools and benchmarks.} The three SmolLM3-3B experts~\citep{smollm3} share an SFT model and specialize through RL in mathematics, code, and instruction following. We evaluate mathematics on AIME 2024 and 2025~\citep{aime}, code on LiveCodeBench v5 and v6~\citep{livecodebench}, and instruction following on IFEval~\citep{ifeval} and IFBench~\citep{ifbench}. The five Qwen3-4B experts~\citep{qwen3} share an OpenThoughts3 SFT model~\citep{openthoughts}. For the SFT experts, we evaluate medicine on MedQA~\citep{medqa}, law on CaseHOLD~\citep{casehold}, and tool use on the telecom domain of \(\tau^2\)-Bench~\citep{tau2}. For the RL experts, we evaluate finance on FinQA~\citep{finqa} and instruction following on IFBench. Table~\ref{tab:S1_eval} gives the sampling settings.

\textbf{Recovery metrics.} Let \(S_d\), \(B_d\), and \(T_d\) denote the domain scores of the student, SFT model, and expert in domain \(d\in\mathcal D\), where each SmolLM3-3B domain score averages its two benchmarks equally. We measure mean recovery across domains by
\[
R=\frac{1}{|\mathcal D|}\sum_{d\in\mathcal D}100\,\frac{S_d-B_d}{T_d-B_d},
\]
and report \(R\) at step 100 alongside its step-averaged value over steps 25, 50, 75, and 100. Three-seed results give the mean and sample standard deviation.

\textbf{Training protocol.} We train each student for 100 steps on 12,800 prompts, using SWUDI to construct the default merged model. Within each of the three seeds in the main comparison, ordinary MOPD and Merge-Guided MOPD start from the same merged model and see prompts in the same order. We set \(\rho_d=0.5\) across all three homogeneous RL domains on SmolLM3-3B, whereas on the heterogeneous Qwen3-4B pool we set \(\rho_d=0.5\) in law and instruction following and \(\rho_d=0\) elsewhere. Appendix~\ref{app:1} details the training and verification rules.

\subsection{Main Results}\label{sec:5-2}

We first compare 100-step multi-domain recovery across student initializations and distillation methods on both suites (Tables~\ref{tab:3} and~\ref{tab:4}). Merge-Guided MOPD reaches 102.49\% mean recovery on SmolLM3-3B and 99.96\% on Qwen3-4B, improving over ordinary MOPD from the same SWUDI merge by 6.38 and 4.30 percentage points, respectively. Across initializations, ordinary MOPD from the merge substantially outperforms ordinary MOPD from the SFT model on both suites, beating 200-step Open-MOPD with \(16\times\) fewer prompts and 100-step IM-MOPD at the same prompt budget. Online merging adds little once the student starts from the merge.

\begin{table}[t]
\centering
\caption{Three-domain recovery on SmolLM3-3B. The SFT model and domain experts anchor recovery at 0\% and 100\%. For Mix RL, we use the original scores and anchors~\citep{open-mopd}. TIES and SWUDI are evaluated at step 0, Open-MOPD at step 200, and all other MOPD methods at step 100. Domain mean averages recovery across domains, and Step avg.\ averages Domain mean over steps 25, 50, 75, and 100. The final SWUDI pair reports mean~$\pm$~SD over three seeds.}
\label{tab:3}
\fontsize{9.0}{11.0}\selectfont
\newcommand{\resultCell}[1]{#1}
\newcommand{\resultPair}[2]{%
  \mbox{#1\hspace{0.9pt}{\color{black!75}\fontsize{8}{9.5}\selectfont$\pm$\hspace{0.9pt}#2}}%
}

\setlength{\tabcolsep}{2.0pt}
\begin{tabularx}{\textwidth}{@{}l*{3}{>{\centering\arraybackslash}X}w{c}{49pt}w{c}{45pt}@{}}
\toprule
 & \multicolumn{3}{c}{\textbf{Recovery by domain (\%)}} & \multicolumn{2}{c}{\textbf{Aggregate recovery (\%)}} \\
\cmidrule(lr){2-4}\cmidrule(lr){5-6}
\textbf{Model / method} & Math & Code & IF & Domain mean & Step avg. \\
\midrule
SFT model & \resultCell{0} & \resultCell{0} & \resultCell{0} & \resultCell{0} & \resultCell{--} \\
Domain experts & \resultCell{100} & \resultCell{100} & \resultCell{100} & \resultCell{100} & \resultCell{--} \\
\midrule
Mix RL~\citep{open-mopd} & \resultCell{58.66} & \resultCell{28.57} & \resultCell{51.87} & \resultCell{46.37} & \resultCell{--} \\
Open-MOPD~\citep{open-mopd} & \resultCell{77.18} & \resultCell{92.88} & \resultCell{94.49} & \resultCell{88.18} & \resultCell{--} \\
SFT + ordinary MOPD & \resultCell{67.27} & \resultCell{91.11} & \resultCell{102.55} & \resultCell{86.97} & \resultCell{72.86} \\
SFT + online merge & \resultCell{76.28} & \resultCell{120.43} & \resultCell{85.60} & \resultCell{94.10} & \resultCell{95.87} \\
\midrule
TIES~\citep{ties-merging} & \resultCell{80.48} & \resultCell{133.84} & \resultCell{102.60} & \resultCell{105.64} & \resultCell{--} \\
TIES + ordinary MOPD & \resultCell{83.48} & \resultCell{116.08} & \resultCell{97.19} & \resultCell{98.92} & \resultCell{99.21} \\
TIES + Merge-Guided MOPD & \resultCell{83.48} & \resultCell{133.42} & \resultCell{94.84} & \resultCell{103.91} & \resultCell{103.59} \\
\midrule
SWUDI~\citep{swudi} & \resultCell{72.97} & \resultCell{102.27} & \resultCell{58.87} & \resultCell{78.04} & \resultCell{--} \\
SWUDI + online merge & \resultCell{77.48} & \resultCell{107.61} & \resultCell{104.32} & \resultCell{96.47} & \resultCell{95.67} \\
SWUDI + ordinary MOPD & \resultPair{84.58}{7.24} & \resultPair{107.58}{4.96} & \resultPair{\textbf{96.18}}{6.52} & \resultPair{96.11}{4.70} & \resultPair{96.25}{1.27} \\
\rowcolor{resultshade}
\textbf{SWUDI + Merge-Guided MOPD} & \resultPair{\textbf{90.69}}{1.97} & \resultPair{\textbf{121.37}}{3.86} & \resultPair{95.41}{13.26} & \resultPair{\textbf{102.49}}{4.40} & \resultPair{\textbf{99.96}}{0.39} \\
\bottomrule
\end{tabularx}
\end{table}

\begin{table}[t]
\centering
\caption{Five-domain recovery on Qwen3-4B. The SFT model and domain experts anchor recovery at 0\% and 100\%. For SFT warm-up + MOPD, we use the original scores and anchors~\citep{im-mopd}. SWUDI is evaluated at step 0, and all MOPD methods at step 100. Domain mean averages recovery across domains, and Step avg.\ averages Domain mean over steps 25, 50, 75, and 100. The final SWUDI pair reports mean~$\pm$~SD over three seeds.}
\label{tab:4}
\fontsize{9.0}{11.0}\selectfont
\newcommand{\resultCell}[1]{#1}
\newcommand{\resultPair}[2]{%
  \mbox{#1\hspace{0.9pt}{\color{black!75}\fontsize{8}{9.5}\selectfont$\pm$\hspace{0.9pt}#2}}%
}

\setlength{\tabcolsep}{1.5pt}
\begin{tabularx}{\textwidth}{@{}l*{5}{>{\centering\arraybackslash}X}w{c}{49pt}w{c}{45pt}@{}}
\toprule
 & \multicolumn{5}{c}{\textbf{Recovery by domain (\%)}} & \multicolumn{2}{c}{\textbf{Aggregate recovery (\%)}} \\
\cmidrule(lr){2-6}\cmidrule(lr){7-8}
\textbf{Model / method} & MedQA & CaseHOLD & FinQA & IFBench & $\tau^2$ & Domain mean & Step avg. \\
\midrule
SFT model & \resultCell{0} & \resultCell{0} & \resultCell{0} & \resultCell{0} & \resultCell{0} & \resultCell{0} & \resultCell{--} \\
Domain experts & \resultCell{100} & \resultCell{100} & \resultCell{100} & \resultCell{100} & \resultCell{100} & \resultCell{100} & \resultCell{--} \\
\midrule
SFT warm-up + MOPD~\citep{im-mopd} & \resultCell{39.3} & \resultCell{55.2} & \resultCell{75.5} & \resultCell{82.6} & \resultCell{42.8} & \resultCell{59.0} & \resultCell{--} \\
IM-MOPD~\citep{im-mopd} & \resultCell{77.10} & \resultCell{84.43} & \resultCell{90.45} & \resultCell{102.96} & \resultCell{89.74} & \resultCell{88.94} & \resultCell{70.44} \\
SFT + ordinary MOPD & \resultCell{6.78} & \resultCell{21.66} & \resultCell{91.57} & \resultCell{102.96} & \resultCell{$-$1.28} & \resultCell{44.34} & \resultCell{28.98} \\
SFT + online merge & \resultCell{75.47} & \resultCell{68.32} & \resultCell{99.81} & \resultCell{105.93} & \resultCell{12.82} & \resultCell{72.47} & \resultCell{60.55} \\
\midrule
SWUDI~\citep{swudi} & \resultCell{75.70} & \resultCell{99.52} & \resultCell{98.31} & \resultCell{104.44} & \resultCell{42.31} & \resultCell{84.06} & \resultCell{--} \\
SWUDI + online merge & \resultCell{91.59} & \resultCell{86.48} & \resultCell{92.13} & \resultCell{106.30} & \resultCell{111.54} & \resultCell{97.61} & \resultCell{96.21} \\
SWUDI + ordinary MOPD & \resultPair{78.89}{2.12} & \resultPair{97.49}{1.11} & \resultPair{\textbf{94.01}}{1.81} & \resultPair{104.94}{1.13} & \resultPair{102.99}{7.51} & \resultPair{95.66}{1.79} & \resultPair{94.42}{1.44} \\
\rowcolor{resultshade}
\textbf{SWUDI + Merge-Guided MOPD} & \resultPair{\textbf{82.94}}{4.69} & \resultPair{\textbf{100.32}}{0.14} & \resultPair{92.01}{1.03} & \resultPair{\textbf{113.83}}{6.30} & \resultPair{\textbf{110.68}}{4.85} & \resultPair{\textbf{99.96}}{1.42} & \resultPair{\textbf{96.79}}{0.99} \\
\bottomrule
\end{tabularx}
\end{table}

On SmolLM3-3B, Mix RL~\citep{open-mopd} over the union of the three domain prompt sets reaches 46.37\% mean recovery, leaving a large gap to every MOPD row in Table~\ref{tab:3}. Appendix~\ref{app:2} provides a local gradient comparison between Mix RL and ordinary MOPD. The five Qwen3-4B experts combine SFT and RL post-training, so a matched Mix RL baseline does not exist for that suite. The closest mixed-training counterpart there is SFT warm-up + MOPD~\citep{im-mopd}, which trains the student on mixed samples from the five experts before MOPD and reaches 59.0\% mean recovery.

\textbf{SmolLM3-3B (RL experts).} From the SWUDI merge, code accounts for the largest gain over ordinary MOPD, rising by 13.79 recovery points at step 100 alongside higher math recovery (Table~\ref{tab:3}). Although ordinary MOPD finishes slightly higher on instruction following, Merge-Guided MOPD achieves higher step-averaged recovery on every training seed. TIES-Merging provides a stress test where the initial merge already exceeds the expert reference at 105.64\% mean recovery while still trailing on math (80.48\%). During distillation, both methods raise math recovery to 83.48\%, but ordinary MOPD drops to 98.92\% overall as its raw code score falls from 23.96 to 22.93. Merge-Guided MOPD instead retains 23.94 on code and reaches 103.91\% mean recovery (+5.00 points, Table~\ref{tab:S3}), showing that it curbs capability erosion even when initialized above the experts.

\FloatBarrier
\textbf{Qwen3-4B (SFT and RL experts).} On Qwen3-4B, Merge-Guided MOPD closes the merged student's main gap in tool use while preserving initial strengths in strong domains (Table~\ref{tab:4}). On \(\tau^2\)-Bench, recovery climbs from 42.31\% at initialization to 110.68\% at step 100, surpassing both the tool expert and ordinary MOPD. On CaseHOLD, ordinary MOPD slips from 99.52\% at step 0 to 97.49\%, whereas Merge-Guided MOPD finishes above the legal expert on all three seeds (100.32\%). On IFBench, where the merge already exceeds the instruction-following expert, Merge-Guided MOPD further raises recovery to 113.83\%, demonstrating simultaneous weak-domain catch-up and strong-domain retention.

\subsection{Training Efficiency and Dynamics}\label{sec:5-3}

\begin{figure}[t]
\centering
\includegraphics[width=\linewidth]{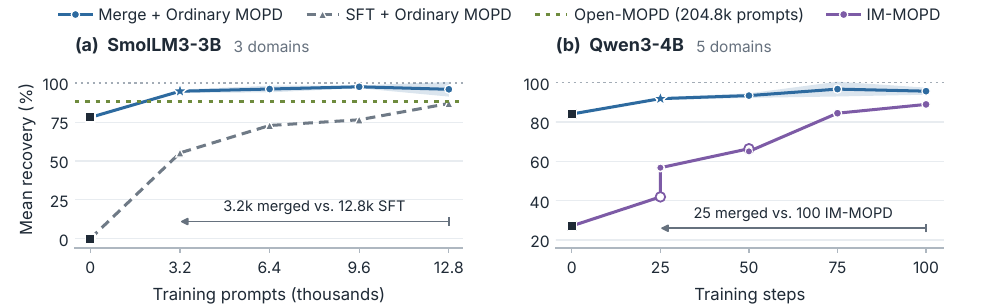}
\caption{From a merged model (squares), Merge + Ordinary MOPD in just 25 steps (stars) already outperforms 100-step SFT + Ordinary MOPD and 100-step IM-MOPD, cutting training steps by \(4\times\) (arrows). Panel~(a) plots training prompts at 128 prompts per step, so 3.2k and 12.8k prompts correspond to 25 and 100 steps against Open-MOPD (204.8k prompts). Open and filled IM-MOPD circles show recovery before and after each~periodic~merge.}\label{fig:5}
\end{figure}

Beyond final recovery, we examine how merging before distillation reduces training cost and shapes trajectories across checkpoints. From the SWUDI merge, just 25 steps of ordinary MOPD already outperform 100 steps of ordinary MOPD from the SFT model on SmolLM3-3B and 100-step IM-MOPD on Qwen3-4B, achieving a \(4\times\) step speedup on both suites (Figure~\ref{fig:5}). On SmolLM3-3B, these 25 steps (3,200 prompts) also beat 200-step Open-MOPD (204,800 prompts) with \(8\times\) fewer steps and \(64\times\) fewer prompts. Under identical hardware allocation, these 25 steps achieve a \(4.1\times\) wall-clock training speedup over 100 steps from the SFT model, while the one-time merge takes under two minutes.

From step 75 to step 100, mean recovery under ordinary MOPD falls by 1.61 points on SmolLM3-3B and 1.05 points on Qwen3-4B. Under Merge-Guided MOPD, mean recovery instead rises over this interval on both models and peaks at step 100 among the four evaluated checkpoints.

\subsection{Component Ablations and Stopping Behavior}\label{sec:5-4}

We finally ablate the three components of Merge-Guided MOPD from the same merged model and examine their effects on empty reasoning traces and response truncation (Table~\ref{tab:5}). A response counts as an empty reasoning trace when the student closes the reasoning block before producing any reasoning content. Appendix~\ref{app:sensitivity} reports a sensitivity analysis over \(\rho_d\) and \(w_{it}\).

\begin{table}[t]
\centering
\caption{Component ablations from the same merged model under one shared seed and prompt order from the three-seed comparisons. Shift, Stop, and Selective denote the domain-specific proxy teacher, stopping correction, and selective down-weighting. Step 100 averages domain recovery at the final checkpoint, and Step avg.\ averages it over steps 25, 50, 75, and 100. The shaded row marks full Merge-Guided MOPD.}
\label{tab:5}
\small
\setlength{\tabcolsep}{0pt}
\begin{tabularx}{\linewidth}{*{3}{w{c}{0.11\linewidth}}*{4}{>{\centering\arraybackslash}X}}
\toprule
\multicolumn{3}{c}{\textbf{Enabled components}} & \multicolumn{2}{c}{\textbf{SmolLM3-3B mean recovery (\%)}} & \multicolumn{2}{c}{\textbf{Qwen3-4B mean recovery (\%)}} \\
\cmidrule(lr){1-3}\cmidrule(lr){4-5}\cmidrule(lr){6-7}
Shift & Stop & Selective & Step 100 & Step avg. & Step 100 & Step avg. \\
\midrule
-- & -- & -- & 100.72 & 96.48 & 94.35 & 93.43 \\
-- & -- & $\checkmark$ & 100.18 & 96.48 & 97.71 & 95.37 \\
$\checkmark$ & -- & $\checkmark$ & 100.10 & 100.24 & 99.07 & 96.84 \\
$\checkmark$ & $\checkmark$ & -- & \textbf{106.24} & 99.75 & 99.06 & 95.94 \\
\rowcolor{resultshade}
$\checkmark$ & $\checkmark$ & $\checkmark$ & 100.03 & \textbf{100.40} & \textbf{101.57} & \textbf{97.83} \\
\bottomrule
\end{tabularx}
\end{table}

Compared with selective down-weighting alone, the proxy logit shift raises step-averaged recovery on both SmolLM3-3B (96.48\% to 100.24\%) and Qwen3-4B (95.37\% to 96.84\%). Over the shift and selective down-weighting alone, stopping correction lifts Qwen3-4B recovery while cutting step-averaged LiveCodeBench empty reasoning rates on SmolLM3-3B (1.71\% to 1.13\%) and IFBench truncation rates on Qwen3-4B (0.97\% to 0.58\%). With the proxy shift and stopping correction active, selective down-weighting improves both metrics on Qwen3-4B. On SmolLM3-3B, it raises step-averaged recovery and reduces the rate of empty reasoning traces on LiveCodeBench from 3.42\% to 1.13\%. On both models, full Merge-Guided MOPD achieves the highest step-averaged recovery and reaches at least 100\% mean recovery at step 100.

\section{Conclusion}\label{sec:6}

Our experiments show that merging expert weights during distillation substantially improves recovery from an SFT model but adds little after a strong initial merge. With this initialization, ordinary MOPD surpasses the final performance of Open-MOPD and IM-MOPD in a fraction of their respective training steps. However, continued imitation can erode the student's strengths in domains where the merged model already matches or outperforms its teacher. To preserve these strengths, Merge-Guided MOPD reuses the merged model as an online reference and further improves final and step-averaged recovery on both suites. These findings suggest that a strong merged model can guide both where distillation begins and what the student should retain.

\bibliographystyle{ieee_fullname}
\bibliography{references}

\FloatBarrier
\clearpage
\appendix
\setcounter{table}{0}
\renewcommand{\thetable}{S\arabic{table}}
\renewcommand{\theHtable}{supp.\arabic{table}}

\section{Appendix}\label{app:repro}

\subsection{Training Data, Sampling, and Verification}\label{app:1}

\begin{table}[!ht]
\centering
\caption{Online verification criteria during training.}
\label{tab:S1}
\fontsize{9.2}{11.5}\selectfont
\setlength{\tabcolsep}{4pt}
\begin{tabularx}{\textwidth}{@{}l>{\raggedright\arraybackslash}X@{}}
\toprule
\textbf{Model and domain} & \textbf{Verification criterion} \\
\midrule
SmolLM3-3B Mathematics & Exact match between the integer in \texttt{\textbackslash{}boxed\{\ldots{}\}} and the reference answer. \\
SmolLM3-3B Code & Extracted code block passes all unit tests in an isolated sandbox. \\
SmolLM3-3B \& Qwen3-4B IF & Response satisfies all instruction constraints paired with the prompt. \\
Qwen3-4B Medicine \& Law & Exact match between the extracted option letter and the reference choice. \\
Qwen3-4B Finance & Exact match for yes/no or date answers, and within 0.15\% relative error for numbers. \\
Qwen3-4B Tool Use (\ensuremath{\tau^{2}}) & No online verifier (sampled-token advantages keep unit weight). \\
\bottomrule
\end{tabularx}
\end{table}

\begin{table}[!ht]
\centering
\caption{Evaluation benchmarks, sampling settings, and sequence limits.}
\label{tab:S1_eval}
\fontsize{9.2}{11.5}\selectfont
\setlength{\tabcolsep}{4pt}
\begin{tabular*}{\textwidth}{@{\extracolsep{\fill}}llccccc@{}}
\toprule
\textbf{Model} & \textbf{Benchmarks} & \textbf{Samples} & \textbf{Temp.} & \textbf{Top-\(p\)} & \textbf{Max gen.} & \textbf{Context} \\
\midrule
SmolLM3-3B & AIME 2024 and 2025 & 64 & 0.6 & 0.95 & 30,000 & 32,768 \\
 & LiveCodeBench v5 and v6 & 10 & 1.0 & 0.95 & 30,000 & 32,768 \\
 & IFEval and IFBench & 4 & 1.0 & 0.95 & 30,000 & 32,768 \\
\addlinespace[2pt]
Qwen3-4B & MedQA, CaseHOLD, FinQA & 3 & 1.0 & 1.0 & 26,624 & 32,768 \\
 & IFBench & 3 & 1.0 & 1.0 & 32,768 & 32,768 \\
 & \(\tau^2\)-Bench telecom (114 tasks) & 1 trial & \multicolumn{3}{c}{Interactive evaluation} & 32,768 \\
\bottomrule
\end{tabular*}
\end{table}

Each MOPD run samples 128 prompts per step, generates one response per prompt (temperature 1.0, top-\(p=1.0\), 16,384-token limit), and performs a single online parameter update per batch for 100 steps. Following IM-MOPD~\citep{im-mopd}, each batch splits prompts evenly across domains. On SmolLM3-3B, training prompts come from the Open-MOPD training split~\citep{open-mopd}, drawing mathematics from DAPO-Math-17k, code from PrimeIntellect and TACO, and instruction following from Nemotron RL prompts. On Qwen3-4B, single-turn training prompts follow IM-MOPD~\citep{im-mopd} and draw from the training splits of MedQA (4- and 5-option), CaseHOLD and Bar Exam QA, FinQA and numeric TAT-QA, and the Nemotron-RL-Ultra instruction-following blend after removing validation and test overlaps. Multi-turn tool-use prompts come from AReaL-tau2-data~\citep{areal-tau2-data} across retail, airline, and telecom dialogues, excluding telecom evaluation and validation tasks so the student predicts the next turn given tool definitions.

During training, Merge-Guided MOPD runs online verification only on normally terminated responses and reads the final answer segment after the end-of-thinking token (Table~\ref{tab:S1}). Table~\ref{tab:S1_eval} lists the evaluation benchmarks, sampling parameters, generation limits, and context windows.

\FloatBarrier
\subsection{Local Analysis of MOPD and Mix RL}\label{app:2}

Mixed-domain reinforcement learning (Mix RL) leaves the student unchanged when domain reward gradients cancel, yet ordinary MOPD with independently trained experts can still improve expected mixed-task reward. We compare the two training paths studied by Ma et al.~\citep{mopd} under exact expected gradients, following the local analysis of branched and mixed updates in Merge-of-Thought Distillation~\citep{merge-of-thought} (Appendix~A).

\textbf{Assumptions and notation.} Let \(\mathcal R_d(\theta)\) denote the expected task reward of policy \(p_\theta\) in domain \(d\), with expectation taken over prompts, student trajectories, and environment responses in that domain. Given finitely many domains, both training paths use the same domain weights \(w_d>0\) with \(\sum_d w_d=1\) and are evaluated on \(\mathcal R(\theta)=\sum_d w_d\mathcal R_d(\theta)\). At a shared starting point \(\theta_0\), let \(g_d=\nabla\mathcal R_d(\theta_0)\) and \(\bar g=\sum_d w_d g_d\), and assume that each \(\mathcal R_d\) is once differentiable at \(\theta_0\) while \(\mathcal R\) is twice differentiable at \(\theta_0\). In each domain, we assume that trajectories sampled by the starting policy (including prompts and environment responses) have finite support and finite positive length (\(1\le T<\infty\)). We also assume that \(p_\theta(y_t\mid h_t)\) is once differentiable at \(\theta_0\) for every valid prefix-and-token pair \((h_t,y_t)\) that occurs with positive probability under the starting policy.

\textbf{One-step updates.} Mix RL updates the student along the mixed reward gradient with step size \(\eta>0\), yielding \(\theta_{\rm mix}=\theta_0+\eta\bar g\). The second path uses the same domain gradients and step size to form the experts \(\theta_d=\theta_0+\eta g_d\), which remain fixed during distillation. The student samples rollouts from \(\theta_0\), queries the corresponding domain experts, and takes one distillation step under the sampled-token objective in Section~\ref{sec:3}. Let \(h_t\) be the \(t\)-th prefix, \(y_t\) the sampled token, and \(s_t=\left.\nabla_\theta\log p_\theta(y_t\mid h_t)\right|_{\theta=\theta_0}\) its score function. Because these conditional probabilities are positive and continuous at \(\theta_0\), finite support and finite length guarantee positivity on a common neighborhood. For sufficiently small \(\eta>0\), a Taylor expansion of each expert's log-probability along \(g_d\) gives
\[
A_{d,t}=\log p_{\theta_d}(y_t\mid h_t)-\log p_{\theta_0}(y_t\mid h_t)
       =\eta\,s_t^\top g_d+o(\eta).
\]
Let \(\mathbb E_{d,0}\) denote expectation under the starting policy in domain \(d\). Because the sampling distribution at \(\theta_0\) has finite support, these expectations are finite sums and admit term-by-term differentiation as \(\eta\to 0^+\). In Section~\ref{sec:3}, the sampled-token loss holds advantages and sampled prefixes constant during differentiation, so each token contributes \(A_{d,t}s_t\) to the student update. With per-response length normalization, we define
\[
F_d=\mathbb E_{d,0}\!\left[\frac{1}{T}\sum_{t=1}^{T}s_ts_t^\top\right],
\qquad v=\sum_d w_d F_d g_d .
\]
Each matrix \(F_d\) is the length-normalized second moment of score vectors (with \(1/T\) inside the expectation) and is therefore positive semidefinite. For a fixed distillation step size \(\gamma>0\), substituting the advantage expansion into the student update gives
\[
\theta_{\rm S}-\theta_0
=\gamma\sum_d w_d\,\mathbb E_{d,0}\!\left[\frac{1}{T}\sum_{t=1}^{T} A_{d,t}s_t\right]
=\gamma\eta v+o(\eta).
\]
Whereas Mix RL sums the raw domain reward gradients \(g_d\), distillation projects each expert update onto sampled token log-probabilities via \(s_t^\top g_d\) and preconditions each domain gradient by \(F_d\). Even when reward gradients from two domains point in opposite directions, distinct \(F_d\) matrices can yield a nonzero net distillation update.

\textbf{Proposition (Local improvement in mixed reward).} Let \(H=\nabla^2\mathcal R(\theta_0)\). If \(\bar g=0\) and \(v^\top H v>0\), then for any fixed \(\gamma>0\) and sufficiently small \(\eta>0\), \(\mathcal R(\theta_{\rm S})>\mathcal R(\theta_{\rm mix})\).

\textbf{Proof.} Because \(\bar g=0\), we have \(\theta_{\rm mix}=\theta_0\), and further exact mixed-gradient steps also remain at \(\theta_0\). A second-order Taylor expansion of \(\mathcal R\) around \(\theta_0\) has zero first-order term, so setting \(\delta=\theta_{\rm S}-\theta_0\) and substituting \(\delta=\gamma\eta v+o(\eta)\) gives
\[
\mathcal R(\theta_{\rm S})-\mathcal R(\theta_{\rm mix})
=\tfrac12\delta^\top H\delta+o(\|\delta\|^2)
=\tfrac12\gamma^2\eta^2\,v^\top H v+o(\eta^2).
\]
Because \(v^\top H v>0\), the leading coefficient is strictly positive, establishing the claim. The two conditions capture reward-gradient cancellation and positive curvature of \(\mathcal R\) along the preconditioned direction \(v\). When all \(F_d\) are identical, \(\bar g=0\) implies \(v=0\) and this second-order gain vanishes.

\textbf{Two-domain example.} Two equally weighted domains reward actions~1 and~0, respectively, and their shared binary policy chooses action~1 with probabilities \(p_1(\theta)=\sigma(4\theta-\log 3)\) and \(p_2(\theta)=\sigma(3\theta)\), where \(\sigma\) is the logistic function. At \(\theta_0=0\), the reward gradients cancel (\(g_1=-g_2=3/4\)), yet \(F_1\neq F_2\) yields \(v>0\), and a sufficiently small distillation step raises mixed reward because \(\mathcal R''(0)>0\). If the bias in \(p_1\) changes to \(+\log 3\), the gradients \(g_d\), score moments \(F_d\), and direction \(v\) remain unchanged, but the same step lowers mixed reward because \(\mathcal R''(0)<0\).

\subsection{Logit Gradients of the Stopping Loss}\label{app:3}

We derive the partial derivatives of the three-way forward KL loss in Section~\ref{sec:4-2} with respect to student logits to show why its stopping signal stays nonzero even when student stop probabilities approach zero. At a valid prefix \(h_t\), expanding the per-prefix stopping loss under frozen expert probabilities gives
\[
\ell_{{\rm stop},d}(h_t;\theta)
= \sum_{k\in\mathcal T_{\rm stop}} p_{E_d}(k\mid h_t)\log\frac{p_{E_d}(k\mid h_t)}{p_\theta(k\mid h_t)}
  + \bigl(1 - P_{E_d}^{\rm stop}(h_t)\bigr)\log\frac{1 - P_{E_d}^{\rm stop}(h_t)}{1 - P_\theta^{\rm stop}(h_t)},
\]
where \(P_\theta^{\rm stop}(h_t)=\sum_{k\in\mathcal T_{\rm stop}}p_\theta(k\mid h_t)\). For fixed \(h_t\), let \(Z=\sum_{u\in\mathcal V}\exp z_\theta(u\mid h_t)\) and \(Z_{\rm cont}=\sum_{u\in\mathcal V_{\rm cont}}\exp z_\theta(u\mid h_t)\) denote the student's partition functions over \(\mathcal V\) and \(\mathcal V_{\rm cont}\). Because \(\log p_\theta(k\mid h_t)=z_\theta(k\mid h_t)-\log Z\), \(\log\bigl(1-P_\theta^{\rm stop}(h_t)\bigr)=\log Z_{\rm cont}-\log Z\), and the three expert target probabilities sum to \(1\), we can rewrite the loss as
\[
\ell_{{\rm stop},d}(h_t;\theta)
= C_{E_d}(h_t)
  - \sum_{k\in\mathcal T_{\rm stop}} p_{E_d}(k\mid h_t)\,z_\theta(k\mid h_t)
  - \bigl(1 - P_{E_d}^{\rm stop}(h_t)\bigr)\log Z_{\rm cont}
  + \log Z,
\]
where \(C_{E_d}(h_t)\) is independent of \(\theta\). Taking partial derivatives with respect to stop-token logits \(z_\theta(k\mid h_t)\) (\(k\in\mathcal T_{\rm stop}\)) and content-token logits \(z_\theta(v\mid h_t)\) (\(v\in\mathcal V_{\rm cont}\)) gives
\[
\frac{\partial \ell_{{\rm stop},d}(h_t;\theta)}{\partial z_\theta(k\mid h_t)}
= p_\theta(k\mid h_t) - p_{E_d}(k\mid h_t),
\qquad
\frac{\partial \ell_{{\rm stop},d}(h_t;\theta)}{\partial z_\theta(v\mid h_t)}
= p_\theta(v\mid \mathcal V_{\rm cont},h_t)\,\bigl(P_{E_d}^{\rm stop}(h_t)-P_\theta^{\rm stop}(h_t)\bigr),
\]
where \(p_\theta(v\mid \mathcal V_{\rm cont},h_t)=\exp z_\theta(v\mid h_t)/Z_{\rm cont}=p_\theta(v\mid h_t)/\bigl(1-P_\theta^{\rm stop}(h_t)\bigr)\) is the student's conditional distribution over content tokens. The gradient on each stop logit therefore equals the difference between student and expert stop probabilities. Whenever \(p_{E_d}(k\mid h_t)>0\) and \(p_\theta(k\mid h_t)\to 0\), this derivative approaches \(-p_{E_d}(k\mid h_t)\) and maintains a non-vanishing upward pull on the stop logit. Meanwhile, content-token gradients take their sign from the total stopping-probability gap and remain bounded according to \(p_\theta(v\mid \mathcal V_{\rm cont},h_t)\), even when \(1-P_\theta^{\rm stop}(h_t)\) is small.

\subsection{Raw Domain Scores}\label{app:6}

\begin{table}[!ht]
\centering
\caption{Raw domain scores for SmolLM3-3B (Table~\ref{tab:3}). For Mix RL, we use the original scores and anchors~\citep{open-mopd}. TIES and SWUDI are evaluated at step 0, Open-MOPD at step 200, and all other MOPD methods at step 100. Domain mean averages normalized recovery across domains, and Step avg.\ averages Domain mean over steps 25, 50, 75, and 100. The final SWUDI pair reports mean~$\pm$~SD over three seeds.}
\label{tab:S3}
\fontsize{9.0}{11.0}\selectfont
\newcommand{\resultCell}[1]{#1}
\newcommand{\resultPair}[2]{%
  \mbox{#1\hspace{0.9pt}{\color{black!75}\fontsize{8}{9.5}\selectfont$\pm$\hspace{0.9pt}#2}}%
}

\setlength{\tabcolsep}{2.0pt}
\begin{tabularx}{\textwidth}{@{}l*{3}{>{\centering\arraybackslash}X}w{c}{49pt}w{c}{45pt}@{}}
\toprule
 & \multicolumn{3}{c}{\textbf{Raw score by domain}} & \multicolumn{2}{c}{\textbf{Mean recovery (\%)}} \\
\cmidrule(lr){2-4}\cmidrule(lr){5-6}
\textbf{Model / method} & Math & Code & IF & Domain mean & Step avg. \\
\midrule
SFT model & \resultCell{16.90} & \resultCell{16.18} & \resultCell{40.70} & \resultCell{0} & \resultCell{--} \\
Domain experts & \resultCell{25.57} & \resultCell{21.99} & \resultCell{48.75} & \resultCell{100} & \resultCell{--} \\
\midrule
Mix RL~\citep{open-mopd} & \resultCell{21.64} & \resultCell{18.78} & \resultCell{46.45} & \resultCell{46.37} & \resultCell{--} \\
Open-MOPD~\citep{open-mopd} & \resultCell{23.59} & \resultCell{21.58} & \resultCell{48.31} & \resultCell{88.18} & \resultCell{--} \\
SFT + ordinary MOPD & \resultCell{22.73} & \resultCell{21.48} & \resultCell{48.96} & \resultCell{86.97} & \resultCell{72.86} \\
SFT + online merge & \resultCell{23.52} & \resultCell{23.18} & \resultCell{47.60} & \resultCell{94.10} & \resultCell{95.87} \\
\midrule
TIES~\citep{ties-merging} & \resultCell{23.88} & \resultCell{23.96} & \resultCell{48.96} & \resultCell{105.64} & \resultCell{--} \\
TIES + ordinary MOPD & \resultCell{24.14} & \resultCell{22.93} & \resultCell{48.53} & \resultCell{98.92} & \resultCell{99.21} \\
TIES + Merge-Guided MOPD & \resultCell{24.14} & \resultCell{23.94} & \resultCell{48.34} & \resultCell{103.91} & \resultCell{103.59} \\
\midrule
SWUDI~\citep{swudi} & \resultCell{23.23} & \resultCell{22.13} & \resultCell{45.44} & \resultCell{78.04} & \resultCell{--} \\
SWUDI + online merge & \resultCell{23.62} & \resultCell{22.44} & \resultCell{49.10} & \resultCell{96.47} & \resultCell{95.67} \\
SWUDI + ordinary MOPD & \resultPair{24.24}{0.63} & \resultPair{22.44}{0.29} & \resultPair{\textbf{48.45}}{0.52} & \resultPair{96.11}{4.70} & \resultPair{96.25}{1.27} \\
\rowcolor{resultshade}
\textbf{SWUDI + Merge-Guided MOPD} & \resultPair{\textbf{24.77}}{0.17} & \resultPair{\textbf{23.24}}{0.22} & \resultPair{48.39}{1.07} & \resultPair{\textbf{102.49}}{4.40} & \resultPair{\textbf{99.96}}{0.39} \\
\bottomrule
\end{tabularx}
\end{table}

\begin{table}[t]
\centering
\caption{Raw domain scores for Qwen3-4B (Table~\ref{tab:4}). For SFT warm-up + MOPD, we use the original scores and anchors~\citep{im-mopd}. SWUDI is evaluated at step 0, and all MOPD methods at step 100. Domain mean averages normalized recovery across domains, and Step avg.\ averages Domain mean over steps 25, 50, 75, and 100. The final SWUDI pair reports mean~$\pm$~SD over three seeds.}
\label{tab:S4}
\fontsize{9.0}{11.0}\selectfont
\newcommand{\resultCell}[1]{#1}
\newcommand{\resultPair}[2]{%
  \mbox{#1\hspace{0.9pt}{\color{black!75}\fontsize{8}{9.5}\selectfont$\pm$\hspace{0.9pt}#2}}%
}

\setlength{\tabcolsep}{1.5pt}
\begin{tabularx}{\textwidth}{@{}l*{5}{>{\centering\arraybackslash}X}w{c}{49pt}w{c}{45pt}@{}}
\toprule
 & \multicolumn{5}{c}{\textbf{Raw score by domain}} & \multicolumn{2}{c}{\textbf{Mean recovery (\%)}} \\
\cmidrule(lr){2-6}\cmidrule(lr){7-8}
\textbf{Model / method} & MedQA & CaseHOLD & FinQA & IFBench & $\tau^2$ & Domain mean & Step avg. \\
\midrule
SFT model & \resultCell{68.58} & \resultCell{61.49} & \resultCell{59.81} & \resultCell{26.78} & \resultCell{10.53} & \resultCell{0} & \resultCell{--} \\
Domain experts & \resultCell{79.79} & \resultCell{73.13} & \resultCell{75.33} & \resultCell{56.78} & \resultCell{78.95} & \resultCell{100} & \resultCell{--} \\
\midrule
SFT warm-up + MOPD~\citep{im-mopd} & \resultCell{73.9} & \resultCell{68.2} & \resultCell{71.1} & \resultCell{53.4} & \resultCell{31.6} & \resultCell{59.0} & \resultCell{--} \\
IM-MOPD~\citep{im-mopd} & \resultCell{77.22} & \resultCell{71.32} & \resultCell{73.84} & \resultCell{57.67} & \resultCell{71.93} & \resultCell{88.94} & \resultCell{70.44} \\
SFT + ordinary MOPD & \resultCell{69.34} & \resultCell{64.01} & \resultCell{74.02} & \resultCell{57.67} & \resultCell{9.65} & \resultCell{44.34} & \resultCell{28.98} \\
SFT + online merge & \resultCell{77.04} & \resultCell{69.45} & \resultCell{75.30} & \resultCell{58.56} & \resultCell{19.30} & \resultCell{72.47} & \resultCell{60.55} \\
\midrule
SWUDI~\citep{swudi} & \resultCell{77.06} & \resultCell{73.08} & \resultCell{75.07} & \resultCell{58.11} & \resultCell{39.47} & \resultCell{84.06} & \resultCell{--} \\
SWUDI + online merge & \resultCell{78.84} & \resultCell{71.56} & \resultCell{74.11} & \resultCell{58.67} & \resultCell{86.84} & \resultCell{97.61} & \resultCell{96.21} \\
SWUDI + ordinary MOPD & \resultPair{77.42}{0.24} & \resultPair{72.84}{0.13} & \resultPair{\textbf{74.40}}{0.28} & \resultPair{58.26}{0.34} & \resultPair{80.99}{5.14} & \resultPair{95.66}{1.79} & \resultPair{94.42}{1.44} \\
\rowcolor{resultshade}
\textbf{SWUDI + Merge-Guided MOPD} & \resultPair{\textbf{77.87}}{0.53} & \resultPair{\textbf{73.17}}{0.02} & \resultPair{74.09}{0.16} & \resultPair{\textbf{60.93}}{1.89} & \resultPair{\textbf{86.26}}{3.32} & \resultPair{\textbf{99.96}}{1.42} & \resultPair{\textbf{96.79}}{0.99} \\
\bottomrule
\end{tabularx}
\end{table}

\FloatBarrier
Tables~\ref{tab:S3} and~\ref{tab:S4} report the raw domain scores behind Tables~\ref{tab:3} and~\ref{tab:4}, where the first two rows anchor all remaining methods. For the three-domain Mix RL baseline, we take raw scores from Table~2 of Gao et al.~\citep{open-mopd} and normalize each domain against the mixed-domain SFT and domain-expert rows of that table. For SFT warm-up + MOPD, the scores, anchors, and mean recovery come from Table~1 of Kim et al.~\citep{im-mopd}, while IM-MOPD step-averaged recovery uses pre-merge evaluations at steps 25 and 50.

\subsection{Sensitivity to the Merge Shift and Selective Down-Weighting}\label{app:sensitivity}

We evaluate sensitivity to the shift weight \(\rho\) and the negative-advantage multiplier \(w\) relative to our default setting (\(\rho=0.5,\ w=0.5\)) in Table~\ref{tab:S8}. Alongside the ablations from Table~\ref{tab:5}, we test \(\rho=1\) in the shifted domains and \(w=0\) on sampled content tokens in verified responses. Within each suite, all runs share the same SWUDI model, prompt order, training settings, and 100-step budget.

\begin{table}[!ht]
\centering
\caption{Sensitivity to the shift weight \(\rho\) and the multiplier \(w\) on negative advantages. The first row gives the default configuration, and each comparison varies one parameter while holding the other at 0.5. Step avg.\ gives equal weight to steps 25, 50, 75, and 100.}
\label{tab:S8}
\small
\setlength{\tabcolsep}{4pt}
\begin{tabular*}{\textwidth}{@{\extracolsep{\fill}}cc*{6}{c}@{}}
\toprule
 & & \multicolumn{3}{c}{\textbf{SmolLM3-3B}} & \multicolumn{3}{c}{\textbf{Qwen3-4B}} \\
\cmidrule(lr){3-5}\cmidrule(l){6-8}
 & & \multicolumn{2}{c}{Mean recovery (\%)} & LiveCodeBench & \multicolumn{2}{c}{Mean recovery (\%)} & IFBench \\
\cmidrule(lr){3-4}\cmidrule(lr){6-7}
\(\rho\) & \(w\) & Step 100 & Step avg. & Avg. empty traces (\%) & Step 100 & Step avg. & Avg. truncation (\%) \\
\midrule
0.5 & 0.5 & 100.03 & 100.40 & 1.13 & 101.57 & 97.83 & 0.58 \\
\addlinespace[3pt]
0 & 0.5 & 100.18 & 96.48 & 1.93 & 97.71 & 95.37 & 0.33 \\
1 & 0.5 & 110.10 & 104.42 & 3.18 & 96.33 & 93.47 & 1.72 \\
\addlinespace[3pt]
0.5 & 0 & 110.34 & 100.65 & 1.73 & 94.29 & 93.03 & 0.58 \\
0.5 & 1 & 106.24 & 99.75 & 3.42 & 99.06 & 95.94 & 0.53 \\
\bottomrule
\end{tabular*}
\end{table}
\FloatBarrier

A larger shift (\(\rho=1\)) raises recovery on SmolLM3-3B yet increases empty reasoning traces on LiveCodeBench, whereas on Qwen3-4B it lowers recovery and increases IFBench truncation. At \(w=0\), step-averaged recovery on SmolLM3-3B changes by only 0.25 points despite a higher step-100 endpoint, while both step-100 and step-averaged recovery drop on Qwen3-4B.

\end{document}